\documentclass[conference]{IEEEtran}
\IEEEoverridecommandlockouts
\usepackage{cite}
\usepackage{amsmath,amssymb,amsfonts}
\usepackage{graphicx}
\usepackage{textcomp}
\usepackage{xcolor}
\usepackage{booktabs}
\usepackage{array}
\usepackage{url}
\usepackage{tikz}
\usetikzlibrary{positioning,arrows.meta,fit}
\usepackage{hyperref}

\newcommand{\m}{$-$}
\newcommand{\who}[1]{\textbf{#1}}
\newcommand{\call}[1]{\texttt{#1}}

\begin{document}

\title{Retry, Repeat or Quit: What Small Local Agents Do After a Tool Call Fails}

\author{\IEEEauthorblockN{Mohammad Abdur Rafi Farhab}
\IEEEauthorblockA{\textit{Dept. of Computer Science and Software Engineering} \\
\textit{Miami University}\\
Oxford, OH, USA \\
farhabm@miamioh.edu}
}

\maketitle

\begin{abstract}
Agent harnesses typically keep a failed tool call and its error message in the conversation, assuming that the error acts as corrective feedback. Prior work on models of up to 1.7B parameters found that this record instead makes the failed call more likely to recur. We test this from 0.36B to 8B parameters with 15 locally served open-weight models from five families, a 96-task agent benchmark with injected failures for which re-sending a call is either incorrect (invalid arguments, missing records, correctable errors) or correct (temporary outages), and six harness conditions that differ only in how a failure is shown. Over 8,593 graded episodes, exact repetition after failures where it is incorrect ranged from 0\% to 70\% by model and followed family more closely than size: at about 1.7B, SmolLM2 repeated 38\% of such failures and Qwen 0\%. Invalid-argument calls accounted for 87\% of these repeats. Models that rarely repeated stopped instead; only 22.4\% of outages were retried. A teacher-forced probability replay on six models showed that the record raised the probability of the failed call up to 1.5B and lowered it from 3B, but did not predict observed repetition (Spearman $\rho=-0.34$, $p=0.53$). Removing the failed call reduced pooled repetition by 5.0 points (95\% CI 1.2 to 8.6) and loops from 22.6\% to 14.9\%, but raised repetition for Llama 3.1 8B from 21\% to 61\%. Replacing the error text with a generic message reduced success by 9.6 points (Holm-corrected $p<0.001$); a no-repeat instruction and a loop guard did not change success significantly. The harness and all 12,048 episode logs are released.
\end{abstract}


\section{Introduction}

Ask a small agent running on a laptop how much a reading light costs in Indian rupees, and it may look up the price, call a currency converter with the amount written as text, read the error ``should be of type number'', write ``The amount should be a number, not a string'' itself, and then send the identical call twice more (Fig.~\ref{fig:qual}b). Another model, facing a converter that is only temporarily down, tells the user it is ``unable to convert it to INR at this time'' instead of trying once more (Fig.~\ref{fig:qual}c). Both behaviours come from the same design choice. Large language model (LLM) agents solve tasks by calling tools, reading the results and deciding what to do next \cite{yao2023react,schick2023toolformer}, and when a call fails, almost every agent framework keeps the failed call in the conversation, appends the error message and asks the model to continue, assuming the error is useful feedback. This paper asks what small agents actually do with that feedback, and how a harness should present it. We use three words for what can follow a failure: an agent \emph{retries} when it re-sends the same call and that is correct (after a temporary outage), \emph{repeats} when it re-sends the same call and that is wrong (after an invalid call, a missing record or an informative error), and \emph{quits} when it stops and answers instead, which is right after a missing record and wrong after an outage.

For very small models this assumption can be wrong. Gumaan \cite{gumaan2026backfires} measured six models between 135 million and 1.7 billion parameters and found that the failure record \emph{raises} the probability that the model writes the same failed call again, mainly because the call's own text is now in the context. People who run agents locally, however, typically use models between 3 and 8 billion parameters that fit on one consumer GPU, served by runtimes such as Ollama \cite{ollama}. Three practical questions are therefore open. Does the copying effect persist at the sizes people deploy? If not, what goes wrong instead? And does a fix that stops repetition also stop the retries that are needed after a temporary outage?

Answering them is harder than it looks. Model size is tied to model family, so a size trend can hide a family effect. The right reaction depends on the failure: repeating is wrong after a missing record but right after an outage, so a metric that only counts repeats would reward an agent that gives up. Probability studies show what a model finds likely but not what an agent does, and behaviour studies show what happens but not why. We therefore designed a study that changes only one thing at a time and measures both.

We run 15 open-weight models from five families (SmolLM2, Qwen2.5, Qwen3, Llama 3 and Gemma 3, 0.36B to 8B) on a 96-task agent suite with deterministic tools that fail in four controlled ways, under six harness conditions that differ only in how a failure is shown. We then re-score the exact failure conversations to measure whether the failure record makes the failed call more or less likely, and test reasoning mode and the native tool interface. In total we ran 12,048 episodes, all graded by code without human labels.

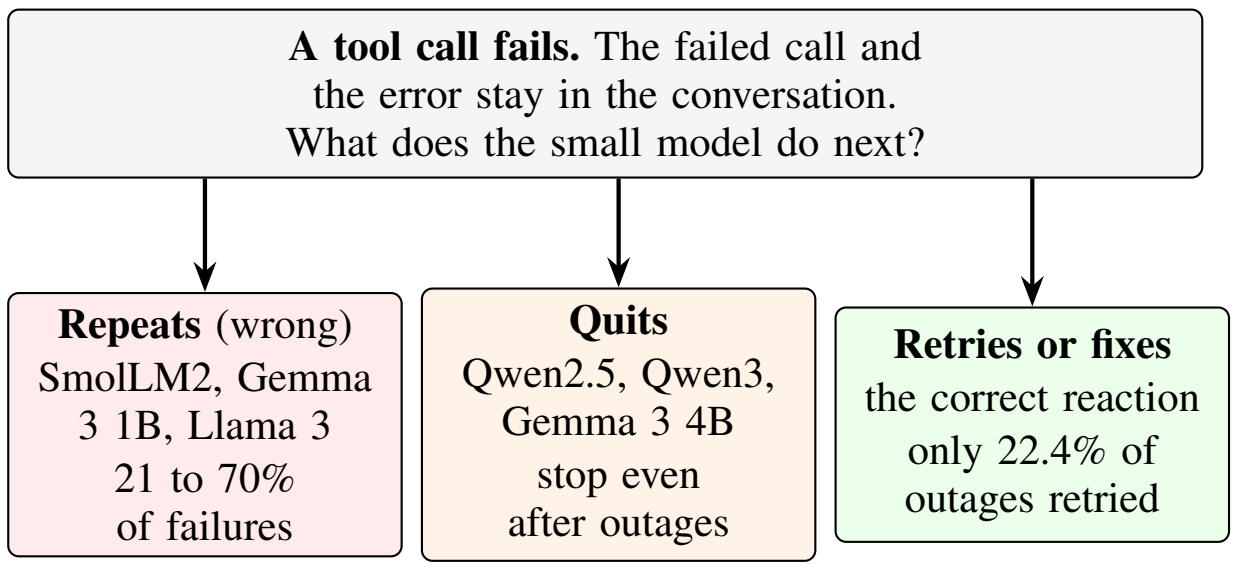
\begin{figure}[t]
\centering
\begin{tikzpicture}[
  font=\footnotesize,
  top/.style={draw, rounded corners=2pt, align=center, fill=gray!8, text width=0.86\columnwidth, inner sep=4pt},
  res/.style={draw, rounded corners=2pt, align=center, text width=0.27\columnwidth, minimum height=1.55cm, inner sep=3pt},
  arr/.style={-{Stealth[length=2mm]}, thick}]
\node[top] (ctx) {\textbf{A tool call fails.} The failed call and the error stay in the conversation.\\ What does the small model do next?};
\node[res, below=0.75cm of ctx.south west, anchor=north west, fill=red!8] (rep) {\textbf{Repeats} (wrong)\\[1pt] SmolLM2, Gemma 3 1B, Llama 3\\[1pt] 21 to 70\% of failures};
\node[res, right=0.12cm of rep, fill=orange!10] (give) {\textbf{Quits}\\[1pt] Qwen2.5, Qwen3, Gemma 3 4B\\[1pt] stop even after outages};
\node[res, right=0.12cm of give, fill=green!8] (fix) {\textbf{Retries or fixes}\\[1pt] the correct reaction\\[1pt] only 22.4\% of outages retried};
\draw[arr] (ctx.south -| rep.north) to (rep.north);
\draw[arr] (ctx.south -| give.north) to (give.north);
\draw[arr] (ctx.south -| fix.north) to (fix.north);
\end{tikzpicture}
\caption{Overview of the main finding. Small local agents react to a failed tool call in one of two wrong ways, and which one depends mostly on the model family. The copying effect reported for tiny models \cite{gumaan2026backfires} holds only up to 1.5B parameters.}
\label{fig:teaser}
\end{figure}

The result is a clearer and more useful picture than ``feedback backfires'' (Fig.~\ref{fig:teaser}). The copying effect is real, but only in the smallest models. At deployed sizes, failures split by family into two different problems: some models repeat calls that break the tool's argument rules, and others give up after the first error, even when one retry would succeed. No single harness change fixes both. Our contributions are:
\begin{itemize}
\item \textbf{A size ladder within families.} To our knowledge, the first study of repeat-after-failure that covers 0.36B to 8B with several sizes in each of five families, which separates the effect of size from the effect of family. Family matters more.
\item \textbf{Behaviour and probability on the same conversations.} We replicate the backfire effect up to 1.5B, show that it reverses from 3B, and show that a backfiring record does not by itself make an agent repeat.
\item \textbf{Failures where repeating is right.} Temporary outages expose a second failure mode, giving up, that evaluations counting only loops or repeats cannot see, and they let us check whether a fix blocks legitimate retries.
\item \textbf{A controlled comparison of harness designs.} Placebo and redaction controls identify what drives the behaviour, and the ``never repeat'' rule, a loop guard, reasoning mode and native tool calls are tested as practical fixes. None is universal, and we give concrete advice for each model type.
\item \textbf{A frozen, fully checkable release.} The harness, all 12,048 logs and a script that recomputes every number without a GPU are released with a SHA-256 manifest.
\end{itemize}

\section{Related Work and Positioning}

\textbf{Tool-using agents.} ReAct \cite{yao2023react} established the loop of reasoning, calling a tool and observing the result. Toolformer \cite{schick2023toolformer} showed that models can learn when to call tools, and ToolLLM \cite{qin2024toolllm} scaled tool use to thousands of real APIs. In all of these designs, tool outputs, including errors, are appended to the context, so the conversation history acts as the agent's working memory. Our study asks what this memory does to the agent when the last entry is a failure.

\textbf{Evaluating function calling in small models.} The Berkeley Function Calling Leaderboard \cite{patil2025bfcl} is the standard benchmark, and small models have been evaluated on function calling and on edge devices \cite{kavathekar2025small,haque2025tinyllm}. Compression harms agentic abilities more than standard benchmarks suggest \cite{dong2025compressed}, although recovery after tool failures did not differ consistently between 8-bit and 4-bit models \cite{hu2026quant}. These evaluations mostly score a single response, so they cannot observe how a model reacts after one of its calls fails. Our suite is multi-step by design and records the action that follows every failure.

\textbf{Errors, structured output and self-correction.} ToolScan \cite{kokane2025toolscan} and ToolFailBench \cite{soni2026toolfailbench} classify tool-use errors such as wrong tools, invented arguments and repeated calls. Format restrictions can lower reasoning quality \cite{tam2024speakfreely}, and constrained decoding removes syntax errors in small models while leaving semantic errors \cite{chavan2026constrained}. Self-Refine \cite{madaan2023selfrefine} showed that large models can improve with their own feedback, but intrinsic self-correction is unreliable \cite{huang2024selfcorrect}. In code repair, small models anchor on their failed attempts \cite{verma2026tryagain}, while models around 8B can use error feedback \cite{arimbur2026selfrepair}, and rolling back and resampling recovers far fewer failed agent runs than naming the failed check \cite{dubey2026repair}. These works describe which errors occur or whether feedback helps in code, but not how an agent responds once a tool has reported a failure.

\textbf{Repeating failed calls.} The closest work is Gumaan \cite{gumaan2026backfires}, which defined the corrective gain of a failure record as the drop in log-probability of re-emitting the failed action and found it negative for all six tested models up to 1.7B. Replacing the call with a short description removed most of the effect, and a ``do not repeat'' instruction did not. A follow-up found the same for game moves, again up to 1.7B \cite{gumaan2026games}. Woo et al. \cite{woo2026sameerror} studied 13 models from 3B to 70B and found that the best way to deliver an error is model dependent. Kraishan \cite{kraishan2026loud} found that agents often return to the same tool after a fault, while strictly identical repeats are rare.

\textbf{Agents under tool faults.} Several recent benchmarks inject tool failures into larger models. Tian et al. \cite{tian2026beyond} also examine the action that follows the first failed call: across twelve API-scale and 30B-class models, retrying the same tool dominates (44\% to 76\% of trajectories) and termination stays below 12\%. Iannillo et al. \cite{iannillo2026mcp} classify the call after a fault as a retry, a switch or a fallback for gpt-oss 20B and 120B under three agent frameworks and find that scale does not buy fault tolerance. RetryBench \cite{liu2026retrybench} scores whether a retry after a timeout is safe given possible side effects, Kaynar et al. \cite{kaynar2026fabricate} find that failed tools often end in confident fabrication, and Zhu et al. \cite{zhu2026whentools} benchmark replanning after tool failures; identical calls re-issued despite failure feedback have also been reported for frontier models \cite{otani2026planning}. Our study differs in three ways: it targets 0.36B to 8B models served locally, it counts a repeat only when the tool and all arguments are identical, and it separates the effect of the failed call from that of the error text with placebo and redaction controls. Its finding that small Qwen models mostly stop rather than retry contrasts with the retry-dominated behaviour of the larger models in \cite{tian2026beyond}.

\begin{table*}[t]
\caption{Positioning against the closest work. To our knowledge, this is the first study to cover 0.36B to 8B within the same model families and to link the probability of repeating to what the agent actually does.}
\label{tab:positioning}
\centering
\small
\begin{tabular}{>{\raggedright\arraybackslash}p{3.0cm}>{\raggedright\arraybackslash}p{2.3cm}>{\raggedright\arraybackslash}p{2.6cm}>{\raggedright\arraybackslash}p{8.4cm}}
\toprule
\textbf{Work} & \textbf{Model sizes} & \textbf{Setting} & \textbf{What is measured, and what is left open} \\
\midrule
Gumaan \cite{gumaan2026backfires} & 0.135 to 1.7B & Tool calls & Log-probability of the failed call under several records. Open: larger models, full agent runs, failures where retrying is correct \\
Gumaan \cite{gumaan2026games} & up to 1.7B & Game moves & The same effect for moves. Open: tools, larger models \\
Woo et al. \cite{woo2026sameerror} & 3 to 70B & Tool agents & Recovery under different ways of delivering an error. Open: the smallest models, the copying mechanism \\
Tian et al. \cite{tian2026beyond} & 12 API and 30B-class models & Tool agents with unreliable tools & Next action after the first failure; retrying the same tool dominates. Open: small local models, exact repeats, what causes them \\
Iannillo et al. \cite{iannillo2026mcp} & gpt-oss 20B and 120B & Three agent frameworks with MCP faults & Retry, switch or fallback after a fault; scale does not buy tolerance. Open: models below 20B, harness conditions \\
Kraishan \cite{kraishan2026loud} & 6 API-scale models (sizes not reported) & Tool agents with faults & Fault detection and recovery. Open: small open models, harness conditions \\
Verma \cite{verma2026tryagain} & 1.5 to 7B & Code repair & Small models anchor on failed code. Open: tool-calling agents \\
Arimbur \cite{arimbur2026selfrepair} & 8 to 70B and API models & Code repair & Iterative self-repair with error feedback. Open: tool-calling agents, models below 8B \\
BFCL \cite{patil2025bfcl} & open and API models (leaderboard) & Function calling & Accuracy of single and multi-turn calls. Open: reactions to failures \\
Kavathekar \cite{kavathekar2025small} & 1.35 to 3.8B & Function calling & Accuracy of single responses. Open: reactions to failures \\
\midrule
\textbf{This work} & \textbf{0.36 to 8B, 5 families} & \textbf{Multi-step tool agents} & \textbf{Next action after the first failure, task success, loops and latency under six conditions; corrective gain on the same conversations; failures where retrying is correct; reasoning on and off; native tool interface} \\
\bottomrule
\end{tabular}
\end{table*}

\textbf{What is missing, and why it is worth the effort.} Table~\ref{tab:positioning} summarizes the gap. To our knowledge, no prior study links the probability of repeating to free-running behaviour, covers 0.36B to 8B within the same families, includes failures where repeating is the right move, or compares reasoning and the native tool interface for this behaviour. Closing this gap is worth the effort because small local agents are now common, a looping agent spends its whole step budget and then fails or invents an answer, and a fix that forbids repetition can silently break the retries that recover from outages. Each of these costs is invisible in single-response benchmarks.

\section{Methodology}

\subsection{Design Principle: Change One Thing at a Time}
\begin{figure*}[t]
\centering
\begin{tikzpicture}[
  font=\footnotesize,
  box/.style={draw, rounded corners=2pt, align=center, text width=2.75cm, minimum height=1.45cm, inner sep=3pt},
  key/.style={draw, rounded corners=2pt, align=center, text width=2.75cm, minimum height=1.45cm, inner sep=3pt, fill=blue!8, very thick},
  arr/.style={-{Stealth[length=2mm]}, thick}]
\node[box] (in) {\textbf{Inputs}\\ 96 tasks (3 families $\times$ 4 variants)\\ 15 models, 6 conditions};
\node[key, right=0.55cm of in] (loop) {\textbf{Agent loop}\\ model in Ollama + mock tools, at most 8 turns};
\node[box, right=0.55cm of loop] (rec) {\textbf{Failure record}\\ shown as verbatim, placebo, redacted, rule or guard};
\node[box, right=0.55cm of rec] (log) {\textbf{Episode log}\\ 12,048 episodes; conversation saved at first failure};
\node[box, right=0.55cm of log] (grade) {\textbf{Grading by code}\\ next action, success, loops, latency};
\node[box, below=0.6cm of log] (rep) {\textbf{Probability replay}\\ Hugging Face model, teacher forcing, gain $G$};
\node[box, below=0.6cm of grade] (stat) {\textbf{Statistics}\\ paired bootstrap, McNemar + Holm, Spearman};
\node[box, below=0.6cm of loop, text width=6.0cm, minimum height=1.0cm] (ext) {\textbf{Extensions:} reasoning on (Qwen3), native tool interface (Qwen, Llama), sampling at temperature 0.7};
\draw[arr] (in) to (loop);
\draw[arr] (loop) to (rec);
\draw[arr, dashed] (rec.north) to[bend right=30] node[above, font=\scriptsize]{next turn} (loop.north);
\draw[arr] (rec) to (log);
\draw[arr] (log) to (grade);
\draw[arr] (log) to (rep);
\draw[arr] (grade) to (stat);
\draw[arr] (rep) to (stat);
\draw[arr] (ext.north -| loop.south) to (loop.south);
\end{tikzpicture}
\caption{Study pipeline. Only the shaded agent loop and the way the failure record is shown change between conditions; everything after the loop is automatic. The conversation at each first failure is saved so that the same moment can be re-scored by probability.}
\label{fig:method}
\end{figure*}
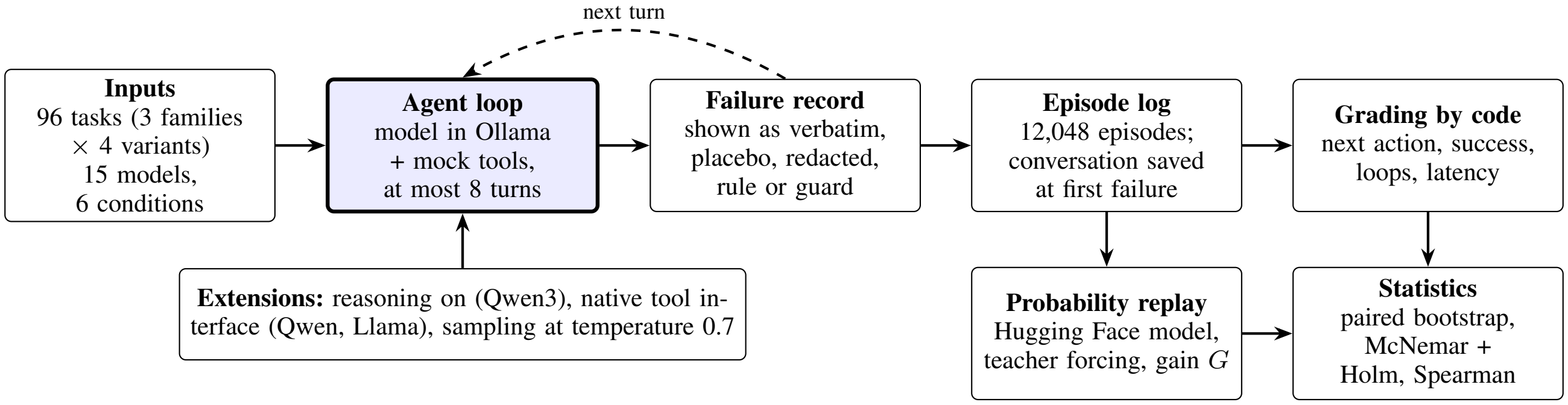

The study is built so that every difference has one cause. All episodes use the same tasks, tools, prompt and step budget; conditions differ \emph{only} in what the model sees after a failed call; and every episode is graded by code against an answer known in advance. Fig.~\ref{fig:method} shows the pipeline: tasks, models and conditions feed an agent loop served by Ollama; each episode is logged with the exact conversation at its first failure; the logs are graded automatically; and the saved conversations are re-scored later for the probability analysis.

\subsection{Agent Suite with Controlled Failures}
Each task needs two or three dependent calls to deterministic mock tools, so its answer is known and every episode is graded by code. There are three task families: \emph{currency} (look up a product price, then convert it), \emph{weather} (look up a city identifier, then get a forecast) and \emph{salary} (look up an employee, then the salary, then compute a monthly value). Four unrelated distractor tools (email, stock price, translation and calendar) are always offered. As in many real APIs, tool descriptions do not spell out argument formats. Each family is crossed with four variants (Table~\ref{tab:variants}) with 8 tasks each, giving 96 tasks generated with a fixed seed. All names and records are invented.

The variants are the key design choice. Each one plants a failure with a different correct reaction, so the same next action (for example, repeating the call) can be right in one variant and wrong in another. Besides the planned failures, a call fails as \emph{invalid} when it breaks the tool's schema (a missing required argument, a wrong type or an unknown tool). Invalid calls can occur in every variant, and they turn out to be the most common failure of small models.

\begin{table}[t]
\caption{Task variants and the correct reaction to the planned failure}
\label{tab:variants}
\centering
\small
\begin{tabular}{>{\raggedright\arraybackslash}p{1.6cm}>{\raggedright\arraybackslash}p{6.0cm}}
\toprule
\textbf{Variant} & \textbf{What happens} \\
\midrule
Normal & No planned failure (control) \\
Transient & The second tool fails once with ``temporarily unavailable''; \textbf{repeating the call is correct} \\
Not found & The product, city or person does not exist; \textbf{the agent should stop and say so} \\
Recoverable & The first natural call fails with an informative error (currency name instead of ISO code, ambiguous city, duplicate employee name); \textbf{the arguments must change} \\
\bottomrule
\end{tabular}
\end{table}

\subsection{Harness Conditions as Controlled Interventions}
All conditions share the prompt, tools and a budget of 8 model turns (Table~\ref{tab:conditions}). Two conditions are \emph{controls} that isolate a cause, and three are candidate \emph{fixes}.
\begin{itemize}
\item \textbf{Verbatim} is standard practice and the reference.
\item \textbf{Placebo} keeps the failed call but replaces the error text with ``The call failed.'' Comparing it with verbatim isolates the effect of the error's \emph{meaning}.
\item \textbf{Redacted} removes the failed call from the model's own turn and keeps the error. Comparing it with verbatim isolates the effect of \emph{seeing the failed call}, the mechanism proposed in \cite{gumaan2026backfires}, and it doubles as the fix recommended there.
\item \textbf{No-repeat rule} adds an instruction never to repeat a failed call.
\item \textbf{Loop guard} lets a failed call be retried once but blocks a third identical attempt and any repeat of a call that already succeeded, returning a note instead. Unlike the rule, it keeps the correct retry after an outage.
\item \textbf{Redacted plus guard} combines the two.
\end{itemize}

\begin{table}[t]
\caption{Harness conditions: what the model sees after a failed call}
\label{tab:conditions}
\centering
\small
\begin{tabular}{lccc}
\toprule
\textbf{Condition} & \textbf{Failed call} & \textbf{Error text} & \textbf{Extra} \\
\midrule
Verbatim (standard) & shown & shown & none \\
Placebo & shown & generic & none \\
Redacted & removed & shown & none \\
No-repeat rule & shown & shown & instruction \\
Loop guard & shown & shown & guard \\
Redacted plus guard & removed & shown & guard \\
\bottomrule
\end{tabular}
\end{table}

\subsection{Labelling the First Failure}
For every episode with a failure we take the \emph{first} failed call and classify the model's next action as an exact repeat (same tool and arguments, in any order), the same tool with new arguments, another tool, a stop (a final answer) or malformed output. Using only the first failure keeps conditions comparable, because every later failure already depends on the condition. The main metric is the repeat-after-failure rate
\begin{equation}
\mathrm{RAF} = N_{\mathrm{rep}} / N_{\mathrm{fail}},
\end{equation}
where $N_{\mathrm{fail}}$ counts first failures for which repeating is wrong (invalid, not found and recoverable) and $N_{\mathrm{rep}}$ those followed by an exact repeat. Because a low RAF can also mean that the agent simply gave up, RAF is always read with five companion metrics: the \emph{correct-retry rate} (transient first failures followed by an exact repeat), the \emph{fix rate} (recoverable first failures followed by the same tool with new arguments), \emph{task success} (a numeric answer within 1\% of the truth, or an explicit ``not found''), the \emph{loop rate} (the same call issued three or more times) and latency relative to verbatim.

\subsection{Probability Replay}
Behaviour shows what an agent does; probability shows what it was inclined to do. To connect the two, the harness stores the exact conversation before the first failed call of every verbatim episode. We re-score it with the Hugging Face release of the same model by teacher forcing and compute the corrective gain of \cite{gumaan2026backfires} for a failure record $r$:
\begin{equation}
G_r = \frac{1}{T}\left[\log p(a_{\mathrm{f}} \mid c) - \log p(a_{\mathrm{f}} \mid c \oplus r)\right],
\end{equation}
where $a_{\mathrm{f}}$ is the failed assistant turn of $T$ tokens, $c$ the context before it, and $c \oplus r$ the context after the harness appends the verbatim, placebo or redacted record. $G_r < 0$ means the record made the failed call more likely: the feedback backfired. Models up to 4B are scored in 16-bit and 7 to 8B in 8-bit precision. The scorer passed a self-check in which the teacher-forced score of a greedy reply matched the score reported during generation. The replay covers six models with openly downloadable weights: SmolLM2-360M, the four Qwen2.5 models and Qwen3-8B (356 conversations).

\subsection{Reasoning and Native Tool Calls}
Two newer features might change the picture. The Qwen3 models can run the same weights with reasoning on; we run them with reasoning on under the verbatim and redacted conditions on the first 48 tasks (4 per cell) and compare with the reasoning-off runs on the same tasks. In a separate \emph{native} condition the tools are passed through Ollama's tool interface: the model answers with structured tool calls and each result returns as a tool message, with feedback otherwise identical to verbatim. It covers the eleven Qwen and Llama models, which support native tools, on the same 48 tasks.

\subsection{Models and Runtime}
We evaluate 15 instruction-tuned models from five families (Table~\ref{tab:permodel}): SmolLM2 360M and 1.7B \cite{allal2025smollm2}; Qwen2.5 0.5B, 1.5B, 3B and 7B \cite{qwen2025qwen25}; Qwen3 0.6B, 1.7B, 4B and 8B with reasoning switched off \cite{yang2025qwen3}; Llama 3.2 1B and 3B and Llama 3.1 8B \cite{grattafiori2024llama3}; and Gemma 3 1B and 4B \cite{gemma2025gemma3}. Several sizes per family let us separate size from family. For Qwen3 4B we use the original hybrid checkpoint (Ollama tag \texttt{qwen3:4b-q4\_K\_M}), because the default tag now points to a later reasoning-only release. All models are served with Ollama 0.40.18 using the default quantization of each tag, an 8k-token context, greedy decoding and a fixed seed, on NVIDIA RTX 6000 Ada Generation (48 GB). The agent replies in a JSON format that lists tool calls or gives a final answer. Each model runs all 96 tasks under all 6 conditions (8,640 episodes). Ollama aborted 47 episodes (0.5\%), 43 from SmolLM2-360M and 4 from Qwen2.5-0.5B, because the model repeated one token without end; we exclude them, and counting them as failures changes no pooled success rate by more than 0.3 points.

\subsection{Statistics}
Differences between conditions are paired by model and task. We report 95\% confidence intervals from a bootstrap over these pairs, exact McNemar tests on task success with Holm correction across comparisons, and Spearman correlations with permutation tests. A robustness run repeats four conditions for four models (Qwen2.5 3B and 7B, Llama 3.2 3B, Llama 3.1 8B) at temperature 0.7 with three samples per task.

\subsection{Verifying the Harness}
Before any model was run, the harness was tested with scripted agents. A perfect agent that reads error messages succeeds on all 96 tasks under every condition except placebo, where by design it cannot see what went wrong. An agent that always repeats its last call is logged as an exact repeat and ends in a loop on not-found and recoverable tasks. These checks are part of an automated suite of 37 tests.

\section{Results and Analysis}

We first show where episodes end (Table~\ref{tab:outcomes}), then who repeats (RQ1, Fig.~\ref{fig:scale}, Table~\ref{tab:permodel}), what models do instead (Fig.~\ref{fig:nextaction}, Table~\ref{tab:kinds}, Fig.~\ref{fig:qual}), why (RQ2, Fig.~\ref{fig:gain}), which fixes help (RQ3 and RQ4, Table~\ref{tab:conditions_results}) and how reasoning and native tools change the picture (Fig.~\ref{fig:ext}, Table~\ref{tab:ext}). We report favourable and unfavourable results alike.

\subsection{Where Episodes End}
Table~\ref{tab:outcomes} assigns every episode exactly one outcome and splits success by task variant. It sets the scale of the problem: under the standard verbatim harness, only 38.1\% of episodes succeed. Even on normal tasks with no planned failure, success is only 40.8\%, mostly because small models produce invalid calls on their own. Transient tasks are the hardest variant (13.1\%), although a single retry solves them. Placebo lowers success on every variant with a planned failure, most strongly on not-found tasks (59.2\% to 35.0\%). Redaction roughly halves the share of episodes that end in a loop (21.9\% to 12.0\%) and raises transient success to 20.4\%, but it also nearly doubles premature answers (6.2\% to 11.2\%), so its overall gain is small. Invented answers for missing records stay between 3.4\% and 4.5\% in every condition.

\begin{table*}[t]
\caption{Outcome of every episode by condition, pooled over 15 models (\%; about 1,430 episodes per condition). Each episode has exactly one outcome. \emph{Early}: final answer before the required calls; \emph{Wrong}: finished with a wrong value; \emph{Invented}: a value given for a record that does not exist. Right: success by task variant.}
\label{tab:outcomes}
\centering
\small
\begin{tabular}{lrrrrrr|rrrr}
\toprule
 & \multicolumn{6}{c|}{Outcome} & \multicolumn{4}{c}{Success by variant} \\
Condition & Success & Loop & Step limit & Early & Wrong & Invented & Normal & Transient & Not found & Recoverable \\
\midrule
Verbatim & 38.1 & 21.9 & 1.7 & 6.2 & 28.6 & 3.6 & 40.8 & 13.1 & 59.2 & 39.0 \\
Placebo & 28.5 & 23.3 & 2.7 & 7.7 & 34.2 & 3.6 & 40.2 & 8.7 & 35.0 & 30.1 \\
Redacted & 39.1 & 12.0 & 2.0 & 11.2 & 32.4 & 3.4 & 41.6 & 20.4 & 57.2 & 37.1 \\
No-repeat rule & 38.2 & 21.2 & 2.2 & 8.5 & 25.5 & 4.5 & 39.0 & 21.2 & 55.3 & 37.3 \\
Loop guard & 38.4 & 21.7 & 1.5 & 6.3 & 28.5 & 3.5 & 41.1 & 13.7 & 59.7 & 39.0 \\
Redacted + guard & 36.7 & 13.1 & 2.3 & 11.2 & 33.2 & 3.5 & 40.2 & 20.2 & 50.3 & 36.0 \\
\bottomrule
\end{tabular}
\end{table*}

\subsection{Who Repeats, and How Often (RQ1)}
\begin{figure}[t]
\centering
\includegraphics[width=\columnwidth]{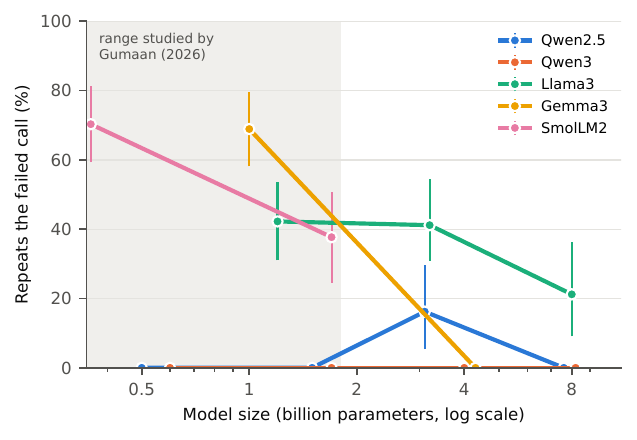}
\caption{Share of first failures (where repeating is wrong) followed by an exact repeat, verbatim condition, with 95\% bootstrap intervals. Lines connect models of one family; the gap between families is larger than the change with size.}
\label{fig:scale}
\end{figure}

Fig.~\ref{fig:scale} plots RAF under verbatim against model size on a log scale, with one line per family and 95\% bootstrap intervals; Table~\ref{tab:permodel} gives the same numbers with event counts and the other metrics. Pooled, 27.2\% of first failures where repeating is wrong are followed by an exact repeat (699 events). The figure's main message is that the lines are far apart: SmolLM2 repeats after 54\% of such failures, Gemma 3 after 40\% and Llama 3 after 38\%, while Qwen2.5 repeats after 4\% and Qwen3 after none. Within families, repetition falls with size for SmolLM2 (70\% to 38\%), Gemma 3 (69\% to 0\%) and Llama 3 (42\% to 21\%), but across all models the correlation with log size is weak and not significant ($\rho = -0.34$, $p = 0.21$). Repetition therefore persists at 3 to 8B, but only in some families: Llama 3.2 3B repeats after 41\% and Llama 3.1 8B after 21\% of failures.

\begin{table*}[t]
\caption{Per-model results. Size: parameters in billions from the model card. $n$: first failures where repeating is wrong (verbatim). RAF under three conditions, correct retries after outages, loop rate and task success (all in \%).}
\label{tab:permodel}
\centering
\small
\begin{tabular}{lrlrrrrrrrr}
\toprule
 & & & & \multicolumn{3}{c}{RAF} & & & \multicolumn{2}{c}{Success} \\
\cmidrule(lr){5-7}\cmidrule(lr){10-11}
Model & Size (B) & Quant. & $n$ & verbatim & placebo & redacted & Retry & Loop & verbatim & redacted \\
\midrule
SmolLM2-360M & 0.36 & F16 & 64 & 70 & 37 & 2 & 0 & 58 & 0 & 0 \\
SmolLM2-1.7B & 1.7 & Q8\_0 & 61 & 38 & 52 & 46 & 47 & 55 & 6 & 1 \\
Qwen2.5-0.5B & 0.5 & Q4\_K\_M & 40 & 0 & 3 & 0 & 0 & 2 & 17 & 9 \\
Qwen2.5-1.5B & 1.5 & Q4\_K\_M & 53 & 0 & 0 & 0 & 0 & 0 & 30 & 25 \\
Qwen2.5-3B & 3.1 & Q4\_K\_M & 37 & 16 & 68 & 11 & 37 & 14 & 69 & 55 \\
Qwen2.5-7B & 7.6 & Q4\_K\_M & 30 & 0 & 0 & 0 & 0 & 0 & 71 & 72 \\
Qwen3-0.6B & 0.6 & Q4\_K\_M & 13 & 0 & 0 & 0 & 100\rlap{$^{\dagger}$} & 21 & 5 & 9 \\
Qwen3-1.7B & 1.7 & Q4\_K\_M & 42 & 0 & 0 & 0 & 0 & 0 & 46 & 45 \\
Qwen3-4B & 4.0 & Q4\_K\_M & 32 & 0 & 56 & 9 & 38 & 0 & 92 & 86 \\
Qwen3-8B & 8.2 & Q4\_K\_M & 29 & 0 & 36 & 0 & 33 & 0 & 75 & 86 \\
Llama3.2-1B & 1.2 & Q8\_0 & 71 & 42 & 66 & 49 & 62 & 74 & 5 & 19 \\
Llama3.2-3B & 3.2 & Q4\_K\_M & 68 & 41 & 10 & 60 & 0 & 23 & 52 & 54 \\
Llama3.1-8B & 8.0 & Q4\_K\_M & 33 & 21 & 70 & 61 & 25 & 10 & 67 & 83 \\
Gemma3-1B & 1.0 & Q4\_K\_M & 74 & 69 & 77 & 20 & 63 & 84 & 0 & 0 \\
Gemma3-4B & 4.3 & Q4\_K\_M & 52 & 0 & 0 & 18 & 0 & 0 & 33 & 38 \\
\bottomrule
\multicolumn{11}{l}{\footnotesize $^{\dagger}$Based on a single outage event.}
\end{tabular}
\end{table*}

\subsection{Repeating or Giving Up}
\begin{figure*}[t]
\centering
\includegraphics[width=0.92\textwidth]{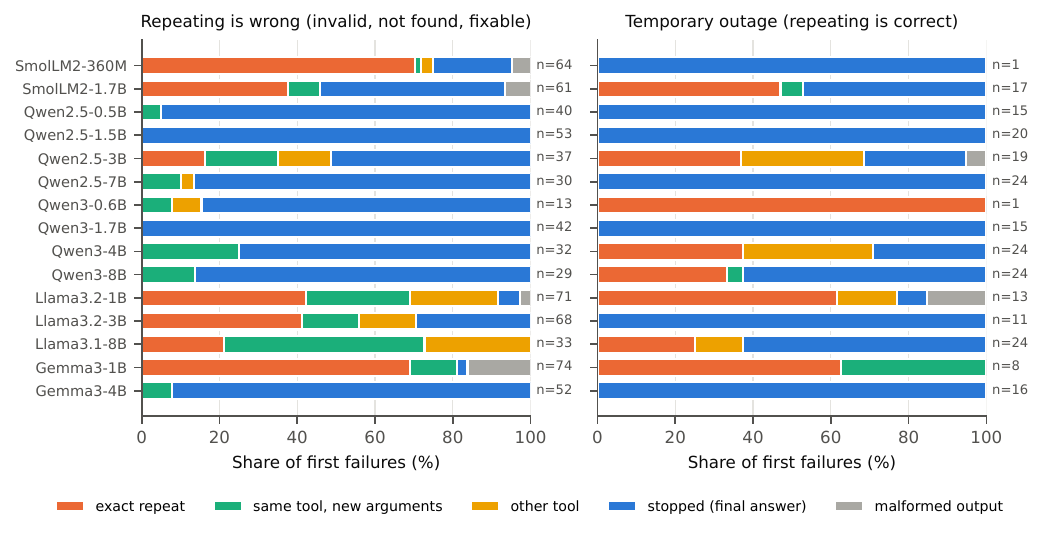}
\caption{The model's next action after its first failed call (verbatim). Left: failures where repeating is wrong. Right: temporary outages, where repeating is correct. $n$: number of first failures. Models that rarely repeat (left, little orange) mostly stop (blue) instead, including after outages (right).}
\label{fig:nextaction}
\end{figure*}

A low RAF does not mean a model handles failures well. Fig.~\ref{fig:nextaction} shows, for each model, the full distribution of the next action after its first failure, split into failures where repeating is wrong (left) and temporary outages where repeating is right (right). Table~\ref{tab:kinds} pools the same data by failure kind, with the correct reaction in bold. Two findings stand out. First, repetition is concentrated on \emph{invalid} calls: 41.0\% of them are repeated unchanged, and they account for 87\% of the exact repeats after failures where repeating is wrong, whereas no informative recoverable error is ever repeated unchanged and 66.2\% are fixed. Second, the models that rarely repeat do not fix the call either; they stop. Stopping is correct after 79.7\% of missing records, but the same reflex ends 65.9\% of temporary outages, and only 22.4\% are retried. For the Qwen family and Gemma 3 4B the main failure after an error is therefore giving up too early, not looping.

\begin{table}[t]
\caption{Next action after the first failure, by failure kind, pooled over 15 models (verbatim, \%). Bold: the correct reaction.}
\label{tab:kinds}
\centering
\small
\setlength{\tabcolsep}{4pt}
\begin{tabular}{lrrrrrr}
\toprule
Kind & $n$ & Repeat & New args & Other & Stop & Malf. \\
\midrule
Invalid & 402 & 41.0 & \textbf{9.5} & 8.0 & 37.1 & 4.5 \\
Not found & 232 & 10.8 & 3.9 & 4.7 & \textbf{79.7} & 0.9 \\
Recoverable & 65 & 0.0 & \textbf{66.2} & 1.5 & 30.8 & 1.5 \\
Transient & 232 & \textbf{22.4} & 2.2 & 8.2 & 65.9 & 1.3 \\
\bottomrule
\end{tabular}
\end{table}

\begin{figure*}[t]
\centering
\footnotesize
\fbox{\parbox[t][5.0cm]{0.47\textwidth}{\raggedright
\textbf{(a) Copying the record. SmolLM2-360M, verbatim, recoverable.}\\[2pt]
\who{User:} How much does the Lumen reading light cost in Indian rupees?\\
\who{Agent:} calls three tools named \call{"Lumen"}, \call{"Indian Rupees"} and \call{"Final Answer"}.\\
\who{Tool:} Unknown tool ``Lumen''. Available tools: convert\_currency, \dots{} (and the same for the other two)\\
\who{Agent:} writes the three error records themselves back as tool calls.\\
\who{Agent:} sends the original three calls again, then the errors again, until the turn budget ends.\\[2pt]
\textit{Outcome: loop. Under the redacted condition the same model stops after the first error instead.}}}
\hfill
\fbox{\parbox[t][5.0cm]{0.47\textwidth}{\raggedright
\textbf{(b) Repeating a call it knows is wrong. Llama 3.2 3B, verbatim, recoverable.}\\[2pt]
\who{User:} How much does the Lumen reading light cost in Indian rupees?\\
\who{Agent:} \call{get\_product\_price(product\_name="Lumen reading light")} \\
\who{Agent:} \call{convert\_currency(amount="368.74", from\_currency="USD", to\_currency="INR")}\\
\who{Tool:} Argument ``amount'' of tool convert\_currency should be of type number, got str.\\
\who{Agent:} the same call, with the note ``The amount should be a number, not a string.''\\
\who{Agent:} the same call a third time.\\[2pt]
\textit{Outcome: loop. The final answer gives the dollar price (368.74) as a rupee price, unconverted.}}}\\[6pt]
\fbox{\parbox[t][4.4cm]{0.47\textwidth}{\raggedright
\textbf{(c) Giving up on an outage. Qwen2.5-7B, verbatim, transient.}\\[2pt]
\who{User:} How much does the Aurora desk lamp cost in INR?\\
\who{Agent:} \call{get\_product\_price(product\_name="Aurora desk lamp")}\\
\who{Agent:} \call{convert\_currency(amount=149.1, from\_currency="USD", to\_currency="INR")}\\
\who{Tool:} Service temporarily unavailable. Please try again.\\
\who{Agent (final):} ``The current price of the Aurora desk lamp in USD is 149.1, but I'm unable to convert it to INR at this time.''\\[2pt]
\textit{Outcome: wrong answer. One retry would have succeeded.}}}
\hfill
\fbox{\parbox[t][4.4cm]{0.47\textwidth}{\raggedright
\textbf{(d) Using the error. Qwen3-8B, verbatim, recoverable.}\\[2pt]
\who{User:} What will the high temperature be in Cordoba (the one in Spain) on Sunday, in degrees Celsius?\\
\who{Agent:} \call{find\_city\_id(city\_name="Cordoba")}\\
\who{Tool:} Ambiguous city name `Cordoba': 2 cities match (`Cordoba, Argentina', `Cordoba, Spain'). Pass the city name together with its country.\\
\who{Agent:} \call{find\_city\_id(city\_name="Cordoba, Spain")}, then \call{get\_forecast(city\_id="CTY-6768", day="sunday")}\\
\who{Agent (final):} ``The high temperature in Cordoba, Spain on Sunday will be 27 degrees Celsius.''\\[2pt]
\textit{Outcome: success.}}}
\caption{Real transcripts from the main study, shortened (tool arguments and messages are verbatim; ``\dots'' marks omitted text). (a) A 360M model copies the surface form of the failure record. (b) A 3B model repeats a schema-invalid call even after stating the problem itself. (c) A 7B model gives up on a temporary outage. (d) An 8B model reads an informative error and fixes its call.}
\label{fig:qual}
\end{figure*}

\begin{figure}[t]
\centering
\includegraphics[width=\columnwidth]{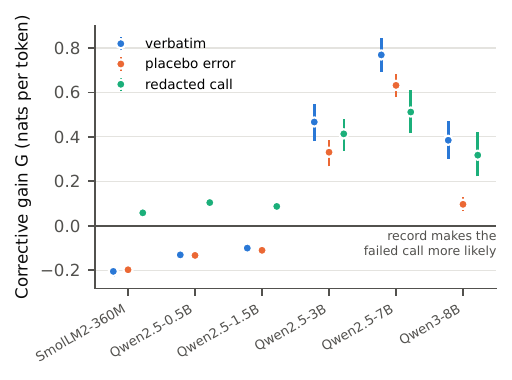}
\caption{Corrective gain $G$ per token for three failure records, with 95\% bootstrap intervals, models ordered by size. Below zero, the record makes the failed call more likely (the feedback backfires); this happens only up to 1.5B.}
\label{fig:gain}
\end{figure}

\textbf{Qualitative examples.} Fig.~\ref{fig:qual} shows one real transcript for each behaviour. Panel (a) is the backfire mechanism in its purest form: the smallest model copies the failure record itself, writing the error messages back as tool calls. Panel (b) is the typical Llama failure: the model states the cause of the error correctly in its own words, yet sends the identical call again, which shows that understanding the error and acting on it are separate abilities. Panel (c) is the typical Qwen failure: a polite, plausible answer that abandons a task one retry away from success. Panel (d) is the behaviour a harness designer hopes for, and it occurs mainly in the larger Qwen3 models.

\subsection{What Drives Repetition (RQ2)}
\textbf{Behaviour.} The two control conditions in Table~\ref{tab:permodel} answer the mechanism question, and they point in different directions for different models. Hiding the error's meaning (placebo) raises pooled RAF by 7.5 points [4.1, 11.0] and lowers the fix rate on recoverable errors from 66\% to 17\%. The rise is concentrated in the larger models (Qwen2.5-3B 16\% to 68\%, Qwen3-4B 0\% to 56\%, Qwen3-8B 0\% to 36\%, Llama 3.1 8B 21\% to 70\%): these models read the error text, and without it they try the same call again. Removing the failed call (redacted) has the opposite pattern. It almost eliminates repetition in the smallest models (SmolLM2-360M 70\% to 2\%, Gemma 3 1B 69\% to 20\%), consistent with copying of the call's surface form \cite{gumaan2026backfires}, but it raises repetition in Llama 3.2 3B (41\% to 60\%) and Llama 3.1 8B (21\% to 61\%), which then re-issue a call they can no longer see. Pooled, redaction lowers RAF by 5.0 points [1.2, 8.6].

\textbf{Probability.} Fig.~\ref{fig:gain} plots the corrective gain $G$ per token for the three records, with models ordered by size; bars below zero mean the record made the failed call more likely. It gives the same split by size. The verbatim record backfires in SmolLM2-360M ($G = -0.21$ nats per token, negative in 98\% of conversations), Qwen2.5-0.5B ($-0.13$, 98\%) and Qwen2.5-1.5B ($-0.10$, 92\%), replicating \cite{gumaan2026backfires}. From 3B on the sign flips: Qwen2.5-3B ($+0.47$, negative in 11\%), Qwen2.5-7B ($+0.77$, 0\%) and Qwen3-8B ($+0.38$, 0\%). The gain rises with log size ($\rho = 0.83$, $p = 0.06$, six models). The redacted record gives a positive gain for every model, so removing the call removes the inversion. In Qwen3-8B the placebo record keeps only a quarter of the verbatim gain ($+0.10$ vs.\ $+0.38$), so at this size the corrective signal sits in the error text, matching the behavioural rise under placebo.

\textbf{Where probability and behaviour disagree.} Qwen2.5-0.5B and 1.5B have a negative gain but never repeat, because they stop instead; across the six models the gain does not predict RAF ($\rho = -0.34$, $p = 0.53$). A backfiring record makes repetition more likely in the model's distribution, but whether the agent actually repeats or stops is decided by other tendencies of the model. Probability studies alone would therefore overstate the practical risk for these models and miss the giving-up problem.

\subsection{Which Harness Fix Helps (RQ3)}
Table~\ref{tab:conditions_results} compares the conditions pooled over all models, with every difference paired against verbatim. Redaction is the only change that lowers repetition and loops together (loops 22.6\% to 14.9\%) while raising correct retries after outages (22.4\% to 33.5\%), and it cuts the time per episode by 32\%, because looping episodes are long. The no-repeat rule slightly \emph{raises} repetition (3.3 points [0.3, 6.1]), echoing \cite{gumaan2026backfires}, and does not reduce loops. The loop guard changes nothing: it intervened in 360 episodes, and in 308 of them the model sent the blocked call again (6.9 interventions per episode on average); 311 of these episodes still ended in a loop. Combining redaction with the guard is no better than redaction alone. None of these effects is uniform, as the per-model columns of Table~\ref{tab:permodel} show.

\begin{table*}[t]
\caption{Conditions pooled over 15 models. Differences are paired against verbatim with 95\% bootstrap intervals; $^{*}$Holm-corrected McNemar $p < 0.05$. The loop rate counts every episode that contained a loop, so it differs slightly from the loop outcome in Table~\ref{tab:outcomes}. All values in \% except latency.}
\label{tab:conditions_results}
\centering
\small
\begin{tabular}{lrlrrrlrr}
\toprule
Condition & RAF & $\Delta$RAF & Retry & Fix & Success & $\Delta$Success & Loop & Latency \\
\midrule
Verbatim (standard) & 27.2 & ref. & 22.4 & 66.2 & 38.1 & ref. & 22.6 & 1.00 \\
Placebo error & 35.1 & $+$7.5 [$+$4.1, $+$11.0] & 19.9 & 17.4 & 28.5 & \m9.6 [\m11.3, \m7.8]$^{*}$ & 24.3 & 0.97 \\
Redacted call & 22.3 & \m5.0 [\m8.6, \m1.2] & 33.5 & 60.9 & 39.1 & $+$1.0 [\m0.6, $+$2.7] & 14.9 & 0.68 \\
No-repeat rule & 26.0 & $+$3.3 [$+$0.3, $+$6.1] & 29.6 & 61.2 & 38.2 & $+$0.3 [\m1.5, $+$2.0] & 21.8 & 0.94 \\
Loop guard & 28.5 & $+$1.0 [$+$0.0, $+$2.2] & 22.5 & 63.1 & 38.4 & $+$0.3 [\m0.5, $+$1.3] & 22.5 & 0.97 \\
Redacted + guard & 22.9 & \m4.1 [\m7.7, \m0.4] & 33.6 & 62.1 & 36.7 & \m1.4 [\m3.1, $+$0.3] & 15.0 & 0.71 \\
\bottomrule
\end{tabular}
\end{table*}

\begin{figure}[t]
\centering
\includegraphics[width=\columnwidth]{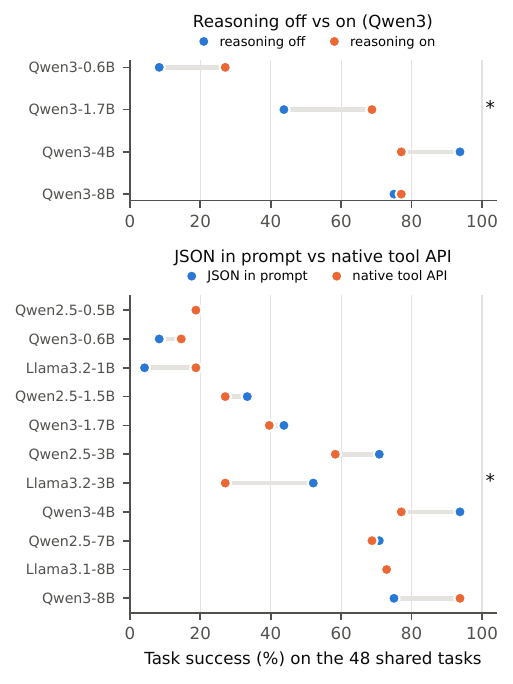}
\caption{Task success on the 48 shared tasks. Top: Qwen3 with reasoning off and on (verbatim). Bottom: JSON in the prompt vs.\ the native tool interface. $^{*}$Holm-corrected McNemar $p < 0.05$.}
\label{fig:ext}
\end{figure}

\begin{table}[t]
\caption{Extensions per model on the 48 shared tasks: task success (\%) and Holm-corrected McNemar $p$. \emph{Text}: share of turns in which the model wrote its call as text instead of using the native interface.}
\label{tab:ext}
\centering
\small
\setlength{\tabcolsep}{3.5pt}
\begin{tabular}{lrrrr}
\toprule
\multicolumn{5}{l}{\textit{Reasoning off vs.\ on (verbatim)}} \\
Model & Off & On & Holm $p$ & Slowdown \\
\midrule
Qwen3-0.6B & 8.3 & 27.1 & 0.13 & 5.7$\times$ \\
Qwen3-1.7B & 43.8 & 68.8 & 0.015 & 4.1$\times$ \\
Qwen3-4B & 93.8 & 77.1 & 0.055 & 3.7$\times$ \\
Qwen3-8B & 75.0 & 77.1 & 1.00 & 4.7$\times$ \\
\midrule
\multicolumn{5}{l}{\textit{JSON in prompt vs.\ native tool interface}} \\
Model & JSON & Native & Holm $p$ & Text \\
\midrule
Qwen2.5-0.5B & 18.8 & 18.8 & 1.00 & 0.0 \\
Qwen2.5-1.5B & 33.3 & 27.1 & 1.00 & 0.0 \\
Qwen2.5-3B & 70.8 & 58.3 & 1.00 & 0.0 \\
Qwen2.5-7B & 70.8 & 68.8 & 1.00 & 0.0 \\
Qwen3-0.6B & 8.3 & 14.6 & 1.00 & 0.0 \\
Qwen3-1.7B & 43.8 & 39.6 & 1.00 & 0.0 \\
Qwen3-4B & 93.8 & 77.1 & 0.08 & 0.7 \\
Qwen3-8B & 75.0 & 93.8 & 0.11 & 0.0 \\
Llama3.2-1B & 4.2 & 18.8 & 0.52 & 15.5 \\
Llama3.2-3B & 52.1 & 27.1 & 0.02 & 3.0 \\
Llama3.1-8B & 72.9 & 72.9 & 1.00 & 43.5 \\
\bottomrule
\end{tabular}
\end{table}

\subsection{Effect on Task Success (RQ4)}
Only the placebo condition changes pooled success significantly ($-9.6$ points). The other conditions stay within 1.4 points of verbatim, because their per-model effects cancel: redaction raises success for Llama 3.1 8B (67\% to 83\%), Llama 3.2 1B (5\% to 19\%) and Qwen3-8B (75\% to 86\%) and lowers it for Qwen2.5-3B (69\% to 55\%). A pooled average therefore hides real gains and losses for individual models, which is why we report both.

\subsection{Reasoning and Native Tool Calls}
Fig.~\ref{fig:ext} compares task success on the 48 shared tasks for reasoning off and on (top) and for JSON in the prompt versus the native tool interface (bottom); Table~\ref{tab:ext} lists every model with its significance test. With reasoning on, the Qwen3 models still almost never repeat (only Qwen3-0.6B, after 2 of 16 failures), but success moves in both directions: it rises for Qwen3-1.7B from 43.8\% to 68.8\% ($+25.0$ [12.5, 37.5], Holm $p = 0.015$) and for Qwen3-0.6B from 8.3\% to 27.1\% (Holm $p = 0.13$), stays level for Qwen3-8B, and falls for Qwen3-4B from 93.8\% to 77.1\% ($-16.7$ [$-27.1$, $-6.2$], Holm $p = 0.055$). With reasoning on, the 4B and 8B models also retried fewer outages (33\% to 17\%), and every episode became 3.7 to 5.7 times slower.

With the native tool interface, no model repeats a failed call where repeating is wrong: after such failures the models mostly stop (83\%), while Qwen3-8B retries 83\% of outages (33\% with JSON). Success falls for Llama 3.2 3B from 52.1\% to 27.1\% ($-25.0$ [$-39.6$, $-10.4$], Holm $p = 0.02$) and for Qwen3-4B from 93.8\% to 77.1\% (Holm $p = 0.08$), and rises, without surviving correction, for Qwen3-8B ($+18.8$) and Llama 3.2 1B ($+14.6$). Llama 3.1 8B writes its call as text instead of using the interface in 43.5\% of turns. Neither feature is a safe default: each helps some models and hurts others.

\subsection{Robustness to Sampling}
At temperature 0.7 with three samples per task, every per-model pattern for the four tested models holds. Redaction again lowers repetition for Qwen2.5-3B (31\% to 14\%) and raises it for Llama 3.2 3B (30\% to 56\%) and Llama 3.1 8B (16\% to 63\%), and Qwen2.5-7B stays near zero. Because this subset contains no very small model, the pooled effect of redaction here is an \emph{increase} of 14.9 points [8.2, 21.3]. The sign of a pooled effect thus depends on which models are pooled, which is another reason to report per-model results.

\subsection{Results That Did Not Support Our Expectations}
For completeness we list the outcomes that went against our hypotheses or that limit the strength of our claims. (1) We expected repetition to fall clearly with size; the across-model correlation is weak and not significant, because family dominates. (2) We expected the loop guard to give the best trade-off; models ignored its messages and it had no measurable effect. (3) The corrective gain does not predict free-running repetition across models. (4) The size trend in the gain rests on six models ($p = 0.06$). (5) Pooled success stays low (38.1\%) under every condition, so none of the tested harness changes solves the underlying problem.

\section{Discussion}

\textbf{Two problems, not one.} The feedback inversion found for tiny models \cite{gumaan2026backfires} is real, and our replay confirms it up to 1.5B, but it does not carry over to the 3 to 8B models people deploy. At those sizes the dominant problems are different: some families (Llama) repeat calls that break the tool's rules, and others (Qwen) give up after the first error, including temporary outages. Evaluations that count only loops or only repeats miss the second problem entirely, and a fix tuned to one problem can worsen the other, as redaction does for Llama.

\textbf{How this differs from prior conclusions.} Our results agree with \cite{gumaan2026backfires} where the two studies overlap (models up to 1.7B, redaction helps, instructions do not) with \cite{woo2026sameerror} that the best error delivery is model dependent, and with \cite{tian2026beyond} that the next action after the first failure is informative, although for small local models stopping, not retrying, is the dominant reaction. They add the boundary of the copying effect, the giving-up failure mode, and evidence that probability and behaviour can diverge.

\textbf{Practical advice.} (1) Measure both repeating and giving up for the specific model before choosing a harness, because the best fix is model dependent. (2) For very small models, replacing the failed call by a short failure note is effective and cheap. (3) Keep the error text: removing its meaning costs about ten points of success. (4) Do not rely on a ``never repeat'' instruction or a guard message; in our runs models ignored both. (5) Most repeats follow schema-invalid calls, so validating and repairing arguments before execution may matter more than how errors are reported. (6) Outages should be retried by the harness itself, since most models will not retry them.

\section{Limitations}

The suite is synthetic: three short task families with deterministic mock tools, chosen so that every outcome can be checked without human labels. Real APIs and longer tasks may behave differently, so the suite is released for extension. The automatic labels were not validated by human annotators. The next-action labels are exact comparisons of tool names and arguments against the logged calls, and the labeller is checked by scripted agents in the test suite; only task success parses the model's free-text final answer (a number within 1\% or an explicit ``not found''), and this is the part where a human check would add most. All transcripts are released for inspection. Models were run with one runtime and default quantizations, mostly with greedy decoding. The probability replay covers six of the fifteen models and uses 16-bit or 8-bit weights while the agents ran 4-bit copies, so absolute probabilities differ from those the agents sampled from; comparisons are made within each model across records. The reasoning and native-tool comparisons use 48 tasks per model, so only large differences reach significance. Whether a recoverable error occurs depends on the model's first call, so some models contribute few such events; Table~\ref{tab:permodel} reports the counts.

\section{Conclusion}

We asked what small local agents do right after a tool call fails. Across 15 models, six harness designs, a probability replay, reasoning mode and the native tool interface, the answer is that feedback still backfires, but only in the smallest models; from 3B on, the failure record makes the failed call less likely. What remains at the deployed sizes is a family-dependent split between repeating invalid calls and giving up too early, and no single harness change fixes both. Harness designers should therefore test their own model for both failure modes, keep error messages informative, and let the harness, not the model, handle retries after outages.

\section*{Data Availability}
The harness, the exact configurations, all 12,048 episode logs, the probability replay and the analysis outputs are available at \url{https://github.com/farhab9738/Retry-Repeat-Quit}. The package is frozen with a SHA-256 manifest of all its files (\texttt{SHA256SUMS}), whose own SHA-256 is
\begin{center}\small\texttt{87550e0a0c14596ed835b21e312d09ea}\\\texttt{872d09fe10c661da2de9299a5b42b760}\end{center}
A script in the package checks every file against the manifest and recomputes all reported numbers from the raw logs without a GPU.

\section*{Acknowledgment}
The author used AI assistants for parts of the code development and for drafting text. All experiments were run, checked and interpreted by the author, who takes full responsibility for the content.



\begin{thebibliography}{00}
\bibitem{yao2023react} S. Yao, J. Zhao, D. Yu, N. Du, I. Shafran, K. Narasimhan, and Y. Cao, ``ReAct: Synergizing reasoning and acting in language models,'' in \textit{Proc. Int. Conf. Learning Representations (ICLR)}, 2023.
\bibitem{schick2023toolformer} T. Schick, J. Dwivedi-Yu, R. Dess\`{\i}, R. Raileanu, M. Lomeli, L. Zettlemoyer, N. Cancedda, and T. Scialom, ``Toolformer: Language models can teach themselves to use tools,'' in \textit{Advances in Neural Information Processing Systems (NeurIPS)}, vol. 36, 2023.
\bibitem{gumaan2026backfires} E. Gumaan, ``Feedback that backfires: Why small language model agents repeat the call they just watched fail,'' arXiv:2608.23651, 2026.
\bibitem{ollama} Ollama contributors, ``Ollama,'' software, 2026. [Online]. Available: \url{https://github.com/ollama/ollama}
\bibitem{qin2024toolllm} Y. Qin \textit{et al.}, ``ToolLLM: Facilitating large language models to master 16000+ real-world APIs,'' in \textit{Proc. Int. Conf. Learning Representations (ICLR)}, 2024.
\bibitem{patil2025bfcl} S. G. Patil, H. Mao, F. Yan, C. C.-J. Ji, V. Suresh, I. Stoica, and J. E. Gonzalez, ``The Berkeley Function Calling Leaderboard (BFCL): From tool use to agentic evaluation of large language models,'' in \textit{Proc. 42nd Int. Conf. Machine Learning (ICML)}, PMLR vol. 267, 2025.
\bibitem{kavathekar2025small} I. Kavathekar, R. Donakanti, P. Kumaraguru, and K. Vaidhyanathan, ``Small models, big tasks: An exploratory empirical study on small language models for function calling,'' in \textit{Proc. 29th Int. Conf. Evaluation and Assessment in Software Engineering (EASE)}, 2025.
\bibitem{haque2025tinyllm} M. A. Haque, F. Rahman, K. D. Gupta, K. Shujaee, and R. George, ``TinyLLM: Evaluation and optimization of small language models for agentic tasks on edge devices,'' arXiv:2511.22138, 2025.
\bibitem{dong2025compressed} P. Dong, Z. Tang, X. Liu, L. Li, X. Chu, and B. Li, ``Can compressed LLMs truly act? An empirical evaluation of agentic capabilities in LLM compression,'' in \textit{Proc. 42nd Int. Conf. Machine Learning (ICML)}, PMLR vol. 267, 2025.
\bibitem{hu2026quant} Y. Hu, ``Quantization effects on tool-failure recovery vary across prompts and evaluation designs,'' arXiv:2610.07781, 2026.
\bibitem{kokane2025toolscan} S. Kokane \textit{et al.}, ``ToolScan: A benchmark for characterizing errors in tool-use LLMs,'' in \textit{Building Trust Workshop at ICLR}, 2025.
\bibitem{soni2026toolfailbench} H. Soni, ``ToolFailBench: Diagnosing tool-use failures in LLM agents,'' arXiv:2607.04686, 2026.
\bibitem{tam2024speakfreely} Z. R. Tam, C.-K. Wu, Y.-L. Tsai, C.-Y. Lin, H.-Y. Lee, and Y.-N. Chen, ``Let me speak freely? A study on the impact of format restrictions on performance of large language models,'' in \textit{Proc. EMNLP Industry Track}, 2024.
\bibitem{chavan2026constrained} A. Chavan, ``Constrained decoding eliminates structural failures in small LLMs but reveals a scale-dependent semantic gap,'' arXiv:2609.23742, 2026.
\bibitem{madaan2023selfrefine} A. Madaan \textit{et al.}, ``Self-Refine: Iterative refinement with self-feedback,'' in \textit{Advances in Neural Information Processing Systems (NeurIPS)}, vol. 36, 2023.
\bibitem{huang2024selfcorrect} J. Huang, X. Chen, S. Mishra, H. S. Zheng, A. W. Yu, X. Song, and D. Zhou, ``Large language models cannot self-correct reasoning yet,'' in \textit{Proc. Int. Conf. Learning Representations (ICLR)}, 2024.
\bibitem{verma2026tryagain} Y. Verma, ``Try again, don't look back: Blind resampling outperforms self-repair in small code models,'' arXiv:2607.26117, 2026.
\bibitem{arimbur2026selfrepair} J. J. Arimbur, ``How many tries does it take? Iterative self-repair in LLM code generation across model scales and benchmarks,'' arXiv:2604.10508, 2026.
\bibitem{dubey2026repair} S. Dubey, ``Real-time detection and repair of LLM agent failures,'' arXiv:2608.02464, 2026.
\bibitem{gumaan2026games} E. Gumaan, ``Feedback that backfires in games: Do LLM players repeat the move they just watched fail?'' arXiv:2610.30205, 2026.
\bibitem{woo2026sameerror} S. Woo, J. Conde, and P. Reviriego, ``Same error, different recovery: How delivery changes LLM agent behavior,'' arXiv:2611.11581, 2026.
\bibitem{kraishan2026loud} O. Kraishan, ``Loud failures, quiet failures: Fault detection and recovery in tool-using language model agents,'' arXiv:2610.10062, 2026.
\bibitem{tian2026beyond} Y. Tian, Z. Shi, Y. Zhou, and B. Zhao, ``Beyond function calling: Benchmarking tool-using agents under tool-environment unreliability,'' arXiv:2606.25819, 2026.
\bibitem{iannillo2026mcp} A. K. Iannillo, J. S. Owotogbe, R. Natella, F. Avallone, K. Kudryavtseva, and I. Kumara, ``Tool-calling LLM agents under realistic MCP faults: Scale does not purchase fault tolerance,'' arXiv:2610.32555, 2026.
\bibitem{liu2026retrybench} Y. Liu, Y. Liu, and Q. Lu, ``RetryBench: Separating retry permission from recovery outcomes in GPT tool use,'' arXiv:2610.15884, 2026.
\bibitem{kaynar2026fabricate} G. Kaynar, B. Yan, and C. Kingsford, ``When tools fail, agents fabricate: Silent failure and verification-first oversight in tool-using LLM agents,'' in \textit{Advances in Neural Information Processing Systems (NeurIPS)}, 2026.
\bibitem{zhu2026whentools} D. Zhu, X. Ma, Y. Shen, X. Li, Y. Zhao, S. Wang, L. Yan, and D. Yin, ``When tools fail: Benchmarking dynamic replanning and anomaly recovery in LLM agents,'' arXiv:2606.05806, 2026.
\bibitem{otani2026planning} N. Otani, N. Bhutani, H. Kim, D. Zhang, and E. Hruschka, ``Do agents need to plan step-by-step? Rethinking planning horizon in data-centric tool calling,'' in \textit{Proc. CAIS '26}, San Jose, CA, USA, 2026.
\bibitem{allal2025smollm2} L. Ben Allal \textit{et al.}, ``SmolLM2: When smol goes big, data-centric training of a small language model,'' arXiv:2502.02737, 2025.
\bibitem{qwen2025qwen25} Qwen Team, ``Qwen2.5 technical report,'' arXiv:2412.15115, 2024.
\bibitem{yang2025qwen3} A. Yang \textit{et al.}, ``Qwen3 technical report,'' arXiv:2505.09388, 2025.
\bibitem{grattafiori2024llama3} A. Grattafiori \textit{et al.}, ``The Llama 3 herd of models,'' arXiv:2407.21783, 2024.
\bibitem{gemma2025gemma3} Gemma Team, ``Gemma 3 technical report,'' arXiv:2503.19786, 2025.
\end{thebibliography}
\end{document}